\documentclass[letterpaper]{article} %
\usepackage{aaai2027}  %
\usepackage[hyphens]{url}  %
\usepackage{graphicx} %
\usepackage{natbib}  %
\usepackage{caption} %
\usepackage{booktabs}
\usepackage{multirow}
\usepackage{amsmath}
\usepackage{amssymb}

\title{Forecast-Guided Interaction Forces for Crowd Simulation}
\author{Tengfeng Lin\textsuperscript{\rm 1}, Donghyun Kwon\textsuperscript{\rm 1}, Chuanbo Hua\textsuperscript{\rm 1}, Yegi Yoo\textsuperscript{\rm 1}, Majid Sarvi\textsuperscript{\rm 2}, Inhi Kim\textsuperscript{\rm 1}\corresponding}
\affiliations{\textsuperscript{\rm 1}KAIST\\
\textsuperscript{\rm 2}The University of Melbourne\\
\{tengfenglin, inhi.kim\}@kaist.ac.kr}

\begin{document}

\maketitle

\begin{abstract}
Accurate crowd simulation is crucial for public safety management and emergency evacuation planning.
Physics-based models such as the Social Force Model characterize pedestrian interactions through interpretable, hand-crafted rules. Recent physics-guided deep learning frameworks learn interaction dynamics from data and support long-term autoregressive simulation.
Despite advances in social, environmental, and macroscopic dynamics modeling, these recent physics-guided frameworks map current and historical crowd states directly to the interaction force, leaving anticipated neighbor motion implicit in their learned representations.
Pedestrian decision-making, however, is inherently anticipatory: individuals modulate their motion based on anticipated encounters beyond the instantaneous proximity available at the current step.
We propose ForCrowd, a crowd simulation framework that uses trajectory forecasts as internal interaction signals to produce forecast-guided interaction forces.
ForCrowd forecasts neighboring trajectories, estimates first-contact time-to-collision (TTC), maps this first-contact TTC to risk energy using an empirically grounded law of pedestrian interactions, and differentiates this energy to obtain an anticipatory force for autoregressive rollout.
Extensive experiments on real-world crowd datasets show that ForCrowd achieves state-of-the-art long-term simulation performance: it attains the best simulation position accuracy while matching real-crowd collision levels most closely.
Beyond the comparison with prior methods, our ablations attribute these gains to the forecast-to-force mechanism, demonstrating the benefit of explicitly modeling anticipation through trajectory forecasts as internal interaction signals.

\end{abstract}

\begin{links}
\small
\let\plainurl\url
\renewcommand{\url}[1]{\mbox{\pdfstartlink attr {/Border [0 0 0]} user {/Subtype /Link /A << /S /URI /URI (#1) >>}\plainurl{#1}\pdfendlink}}
\link{Code}{https://github.com/cifang-Kasit/ForCrowd}
\end{links}

\section{Introduction}
\label{sec:introduction}

\begin{table*}[t]
\centering
\begin{tabular}{lccccc}
\toprule
Model & A.R. & P.I. & Guidance & Inputs & A.F. \\
\midrule
STGCNN~\citep{mohamed2020social} & $\times$ & $\times$ & -- & Traj. & $\times$ \\
PECNet~\citep{mangalam2020not} & $\times$ & $\times$ & -- & Traj. & $\times$ \\
MID~\citep{gu2022stochastic} & $\times$ & $\times$ & -- & Traj. & $\times$ \\
PCS~\citep{zhang2022physics} & $\checkmark$ & $\checkmark$ & SFM & Traj., Dest., Obs. & $\times$ \\
NSP~\citep{yue2022human} & $\checkmark$ & $\checkmark$ & SFM & Traj., Dest., Env. & $\times$ \\
SPDiff~\citep{chen2024social} & $\checkmark$ & $\checkmark$ & SFM, Equiv. & Traj., Dest., Obs. & $\times$ \\
EnvSocial-Diff~\citep{zhao2026envsocial} & $\checkmark$ & $\checkmark$ & SFM, Env. & Traj., Dest., Env. & $\times$ \\
STDDN~\citep{liu2026stddn} & $\checkmark$ & $\checkmark$ & SFM, Macro. & Traj., Dest., Obs. & $\times$ \\
\textbf{ForCrowd} & $\checkmark$ & $\checkmark$ & SFM, Equiv. & Traj., Dest., Obs. & $\checkmark$ \\
\bottomrule
\end{tabular}
\caption{Comparison of deep learning models for crowd simulation. A.R.: autoregressive rollout for long-term simulation; P.I.: physics-informed; A.F.: anticipatory force; Traj.: observed trajectories; Dest.: destinations; Obs.: static obstacle positions; Env.: structured environmental context beyond obstacle positions; Equiv.: equivariance; Macro.: macroscopic continuity regularization.}
\label{tab:rw_comparison}
\end{table*}

Accurate crowd simulation is crucial for public safety management, emergency evacuation planning, and the design of crowded spaces.
Given an observed crowd-state history, known destinations, and static scene geometry, crowd simulation generates the trajectories of all pedestrians over long horizons~\citep{chen2024social}.
Open-loop trajectory prediction maps observed histories to future positions~\citep{alahi2016social,mohamed2020social}.    By contrast, closed-loop crowd simulation repeatedly  updates every pedestrian from its own evolving simulated state, so each predicted action changes the interactions encountered in subsequent steps.
Consequently, small local errors can accumulate over long rollouts into trajectory drift, implausible encounters, and collisions~\citep{liu2026stddn}.
A crowd simulation model should therefore reproduce observed  pedestrian behavior while maintaining physically plausible interactions throughout the rollout.

Classical approaches model pedestrians through hand-crafted rules or interaction forces, most notably the Social Force Model (SFM)~\citep{helbing1995social}, and offer interpretable mechanisms for destination attraction and collision avoidance.
Their simplified assumptions, however, struggle to represent the nonlinear and heterogeneous behaviors observed in real crowds.
Physics-infused crowd simulation (PCS)~\citep{zhang2022physics} began to bridge this gap by integrating learnable interaction dynamics with physical structure.
SPDiff~\citep{chen2024social} further combined social-force decomposition with a diffusion model and multi-frame rollout training, demonstrating that social-physics-informed generative models can support accurate long-term simulation.
Recent methods have expanded this framework by explicitly encoding environmental context and individual--group interaction in EnvSocial-Diff~\citep{zhao2026envsocial} and by using macroscopic continuity dynamics to regularize microscopic trajectories in STDDN~\citep{liu2026stddn}.
Despite these advances, current models still map current and historical crowd states directly to the interaction force that drives the next state update, so anticipated neighbor motion remains implicit in the learned force component.

Anticipation is nevertheless a fundamental component of pedestrian interaction:
empirical studies show that pedestrians visually anticipate collisions and adjust their paths before an immediate stimulus--response reaction becomes necessary~\citep{moussaid2011simple}.
Early anticipatory simulation models predict neighbors' future positions by extrapolating their current motion,
preventing the oscillatory and delayed collision responses of purely reactive navigation~\citep{paris2007predictive}.
More importantly, a statistical-mechanical analysis of large collections of human motion data showed that
the interaction energy between pedestrians is governed by their projected first-contact time-to-collision (TTC),
following a universal power law~\citep{karamouzas2014power}.
Differentiating this energy yields a force that is fundamentally anticipatory in nature.
The learned crowd simulators reviewed above do not explicitly model this form of anticipatory interaction.
The physical structure embedded in current studies ranges from destination attraction to macroscopic continuity,
while anticipation itself remains implicit in the learned force component.

\begin{figure*}[t]
\centering
\includegraphics[width=\textwidth]{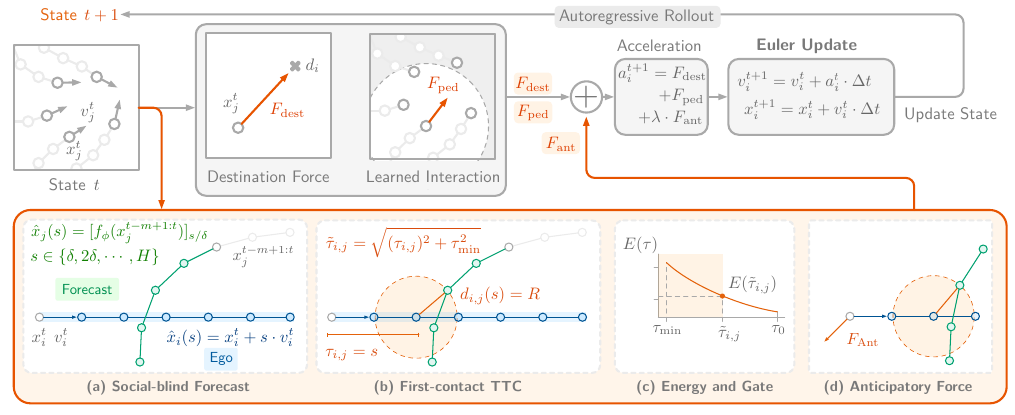}
\caption{Overview of the ForCrowd framework.}
\label{fig:pipeline}
\end{figure*}

We propose \textbf{ForCrowd} (see Figure~\ref{fig:pipeline}), a crowd simulation framework that uses trajectory forecasts as internal interaction signals through an explicit forecast-to-force mechanism.
At each rollout step, a lightweight trajectory forecasting model predicts the future motion of surrounding pedestrians from their updated histories.
For each pedestrian pair, ForCrowd computes the first-contact TTC between the forecasted neighbor trajectory and the pedestrian's own undisturbed constant-velocity motion.
It maps this encounter to TTC-based risk energy using the empirically grounded law and differentiates the accumulated energy with respect to the pedestrian's position to obtain an anticipatory force.
The resulting force augments the destination and learned pedestrian interaction forces before the model advances to the next state,
forming an interpretable chain from predicted motion, through collision risk, to anticipatory force.

Our contributions are summarized as follows:
\begin{itemize}
    \item We formulate trajectory forecasts as internal interaction signals for crowd simulation and introduce a forecast-to-force mechanism
    that maps predicted encounters into TTC-based risk energy and energy-derived anticipatory forces.
    \item ForCrowd achieves state-of-the-art joint performance across four real-world crowd simulation benchmarks, attaining the best simulation position accuracy and the smallest collision deviation from real-crowd levels.
    \item Through  ablation studies, we show that the improvements come from the forecast-to-force mechanism and that this mechanism benefits from history-conditioned forecasts, first-contact TTC, and near-contact power-law amplification      .
\end{itemize}

\section{Related Work}
\label{sec:related_work}

\subsection{Crowd Simulation}
Early studies model crowds with rule-based approaches, most prominently the Social Force Model, which represents pedestrians as particles driven by destination attraction and repulsive interaction forces~\citep{helbing1995social}.
Calibrated variants improve realism~\citep{johansson2007specification}, but such rule-based approaches limit the reproduction of the nonlinear and heterogeneous behaviors of real crowds.
Data-driven research first advanced open-loop trajectory prediction, learning social interactions from observed histories~\citep{alahi2016social,gupta2018socialgan,mohamed2020social,mangalam2020not,gu2022stochastic}; these models map observed context to future positions but are not required to sustain long autoregressive rollouts.
Physics-guided learning brought learned components into long-term simulation: PCS replaces core SFM terms with graph neural networks~\citep{zhang2022physics}, and NSP learns key SFM parameters inside a differentiable dynamical system~\citep{yue2022human}.
SPDiff  incorporates social-force decomposition  into a conditional diffusion model and trains it on multi-frame                        rollouts~\citep{chen2024social}. Subsequent work builds on this approach to closed-loop crowd simulation.
   EnvSocial-Diff~\citep{zhao2026envsocial} encodes structured environmental context and individual--group interaction,     while STDDN~\citep{liu2026stddn} regularizes microscopic rollouts with macroscopic continuity dynamics  .
Table~\ref{tab:rw_comparison} compares these models in terms of autoregressive rollout, physics-informed guidance, input information, and anticipatory force. Among the reviewed learned simulators, none explicitly converts predicted motion into anticipatory interaction forces.

\subsection{From Predicted Motion to Anticipatory Force}
\begingroup%
The use of predicted motion in interaction modeling is motivated by empirical studies showing that people visually anticipate collisions and act before instantaneous proximity demands a reaction~\citep{moussaid2011simple}.
Rule-based models operationalize extrapolated future motion through collision-aware velocity selection, expected-collision-point repulsion, or encounter-dependent force scaling~\citep{paris2007predictive,karamouzas2009predictive,zanlungo2011social}.
A statistical-mechanical analysis of real crowd data further showed that the pairwise interaction energy between pedestrians is governed by the projected first-contact time-to-collision (TTC), and the negative gradient of this energy defines a force that is fundamentally anticipatory in nature~\citep{karamouzas2014power}.
                                These rule-based simulators, however, rely on fixed kinematic extrapolation        to anticipate encounters and on hand-crafted rules to update pedestrian trajectories.

\begingroup
Fixed kinematic extrapolation can miss changes in speed or direction that a learned trajectory predictor can anticipate from observed motion.
In robot navigation, learned forecasts of surrounding pedestrians' trajectories provide the robot with information about its environment and help it plan its own path~\citep{trautman2010unfreezing,chen2019crowd}.
In crowd simulation, all pedestrians are updated jointly.
From the current crowd state, the simulator forecasts the trajectories of each pedestrian's neighbors.
These predicted trajectories are then used to compute the interaction force on that pedestrian.
This force contributes to the pedestrian's next acceleration as the simulator advances the crowd state by one time step.
Together, the updated positions form part of the crowd state for the next round of forecasts, so each pedestrian's movement can influence its neighbors' responses at the next step.
The learned crowd simulators reviewed above do not explicitly use predicted neighbor trajectories to compute these interaction forces.\endgroup

In contrast, ForCrowd retains the social-force decomposition and multi-frame rollout training of learned simulators and uses trajectory forecasts as internal interaction signals for long-term simulation.

\par\endgroup

\section{Preliminaries}
\label{sec:preliminaries}

\subsection{Problem Formulation}
\label{sec:formulation}

For a crowd of $N$ pedestrians, the state at simulation step $t$ is $Q^{t} = \{\mathbf{x}^{t}, \mathbf{v}^{t}, \mathbf{a}^{t}, \mathbf{g}, \mathbf{h}^{t}\}$, which comprises the positions $\mathbf{x}^{t} \in \mathbb{R}^{N \times 2}$, velocities $\mathbf{v}^{t} \in \mathbb{R}^{N \times 2}$, accelerations $\mathbf{a}^{t} \in \mathbb{R}^{N \times 2}$, known destinations $\mathbf{g} \in \mathbb{R}^{N \times 2}$, and recent histories $\mathbf{h}^{t} = (\mathbf{x}^{t-m+1:t}, \mathbf{v}^{t-m+1:t}, \mathbf{a}^{t-m+1:t})$ with window length $m$, where subscripts index individual pedestrians, e.g., $\mathbf{x}_i^{t}$.
A simulation model $F_{\theta}$ starts from the initial state and generates the next state from the current one,
\begin{equation}
Q^{t+1} = F_{\theta}\left(Q^{t}, E\right),
\label{eq:iteration}
\end{equation}
which is iterated over the full horizon, where $E$ denotes the positions of static obstacles in the scene.
For physically consistent updates, the model directly outputs the accelerations $\mathbf{a}^{t+1}$, and the state advances by forward Euler integration at the native frame interval $\Delta t$ of the dataset, i.e., $\mathbf{v}^{t+1} = \mathbf{v}^{t} + \mathbf{a}^{t}\,\Delta t$ and $\mathbf{x}^{t+1} = \mathbf{x}^{t} + \mathbf{v}^{t}\,\Delta t$, consistent with the forward-difference convention of the ground-truth labels.

\subsection{Social Force Model}
\label{sec:sfm}

The Social Force Model describes crowd motion as a particle system in which the acceleration of pedestrian $i$ combines a destination attraction with repulsive interactions from neighboring pedestrians and static obstacles~\citep{helbing1995social}:
\begin{equation}
m_i\, \mathbf{a}_i \;=\; \mathbf{F}_{\mathrm{dest},i} \;+\; \sum_{j \neq i} \mathbf{F}_{\mathrm{ped},ij} \;+\; \sum_{o} \mathbf{F}_{\mathrm{obs},io} .
\label{eq:sfm}
\end{equation}
The destination force takes the analytic form $\mathbf{F}_{\mathrm{dest},i} = m_i\,(v_i^{d}\,\mathbf{n}_i^{D} - \mathbf{v}_i)/\tau_{\mathrm{dest}}$, which relaxes the current velocity toward the desired speed $v_i^{d}$ along the destination direction $\mathbf{n}_i^{D}$ with timescale $\tau_{\mathrm{dest}}$, where $m_i$ is a coefficient for individuals.
Physics-guided simulation methods retain this decomposition and the analytic destination force $\mathbf{F}_{\mathrm{dest},i}$, and replace the hand-crafted repulsive terms, i.e., $\sum_{j \neq i} \mathbf{F}_{\mathrm{ped},ij} + \sum_{o} \mathbf{F}_{\mathrm{obs},io}$, with learned interaction modules trained on real trajectories~\citep{zhang2022physics,yue2022human,chen2024social}.

\subsection{Anticipatory Interaction Law}
\label{sec:law}

A statistical-mechanical analysis of large collections of real pedestrian motion data showed that the pairwise interaction energy between pedestrians is governed by their projected first-contact time-to-collision (TTC) $\tau$, following a universal power law~\citep{karamouzas2014power}:
\begin{equation}
E(\tau) \;=\; \frac{k}{\tau^{2}}\, \exp\!\big(-\tau/\tau_0\big),
\label{eq:law}
\end{equation}
where $k$ sets the interaction strength and $\tau_0$ is a cutoff timescale.
The negative spatial gradient of this energy acts as an interaction force,
\begin{equation}
\mathbf{F}_{ij} \;=\; -\,\nabla_{\mathbf{x}_i} E(\tau_{ij}),
\label{eq:lawforce}
\end{equation}
where $\tau_{ij}$ is the projected first-contact TTC between pedestrians $i$ and $j$; because $\tau_{ij}$ looks ahead to a potential future contact, this force responds to encounters before they occur.
In the original law~\citep{karamouzas2014power}, $\tau$ is obtained by extrapolating both pedestrians linearly at their current velocities, a fixed kinematic assumption embedded in the law itself.
ForCrowd adapts this energy form and replaces the neighbor-side constant-velocity extrapolation with history-conditioned forecasts, as described in Sec.~\ref{sec:method}.

\section{ForCrowd: The Proposed Method}
\label{sec:method}

To make anticipation explicit, ForCrowd forecasts how neighbors will move, maps each predicted encounter to a first-contact time-to-collision, converts it to risk energy, and differentiates the energy to obtain an anticipatory force that the model executes at the next step.
Following the social-force decomposition retained by physics-guided simulation methods (Sec.~\ref{sec:sfm}), ForCrowd composes the acceleration of pedestrian $i$ from three terms, with masses set to unity as in prior implementations:
\begin{equation}
\mathbf{a}_i^{t+1} \;=\; \mathbf{F}_{\mathrm{dest},i}^t \;+\; \mathbf{F}_{\mathrm{ped},i}^t \;+\; \lambda\, \mathbf{F}_{\mathrm{ant},i}^t ,
\label{eq:decomposition}
\end{equation}
where $\mathbf{F}_{\mathrm{dest}}$ is the analytic destination force of Sec.~\ref{sec:sfm}, $\mathbf{F}_{\mathrm{ped}}$ is a learned interaction term produced by a neural module conditioned on the current spatial neighborhood and each pedestrian's motion history (Sec.~\ref{sec:parameterization}), and $\mathbf{F}_{\mathrm{ant}}$ is the forecast-guided interaction force introduced in this work, referred to below as the anticipatory force and scaled by a gain $\lambda$.
This decomposition assigns proximity-based reaction to $\mathbf{F}_{\mathrm{ped}}$ and risk based on first-contact TTC along the forecasted futures to $\mathbf{F}_{\mathrm{ant}}$; the two terms therefore cover complementary mechanisms.
$\mathbf{F}_{\mathrm{dest}}$, $\mathbf{F}_{\mathrm{ped}}$, and the multi-frame rollout training recipe follow the configuration of prior physics-guided simulators~\citep{chen2024social,liu2026stddn}; the rest of this section focuses on the mechanism that produces $\mathbf{F}_{\mathrm{ant}}$.
Figure~\ref{fig:pipeline} illustrates the framework.
We first describe the social-blind neighbor forecasting model (Sec.~\ref{sec:forecasting}), then the forecast-to-force mechanism (Sec.~\ref{sec:interface}), the base interaction model (Sec.~\ref{sec:parameterization}), and finally the training procedure (Sec.~\ref{sec:training}).

\subsection{Social-Blind Neighbor Forecasting}
\label{sec:forecasting}

ForCrowd makes the anticipated future an explicit intermediate variable through a lightweight trajectory forecasting model.
At every rollout step, a single-layer long short-term memory (LSTM) model $f_{\phi}$ maps each pedestrian's own position history to its future positions,
\begin{equation}
\hat{\mathbf{x}}_j(s) \;=\; \big[f_{\phi}\!\big(\mathbf{x}_j^{\,t-m+1:t}\big)\big]_{s/\delta}, \qquad s \in \{\delta, 2\delta, \dots, H\},
\label{eq:forecast}
\end{equation}
where $\delta$ is the forecast interval and $H$ the forecast horizon. Here $t-m+1:t$ indexes the last $m$ observations sampled at interval $\delta$, ending at the current simulation step.
The input is social-blind by design, so each forecast captures a history-conditioned continuation of the pedestrian's ongoing motion without access to neighboring agents (Figure~\ref{fig:pipeline}(a)).
Before being coupled to the simulator, the model is pretrained with a standard displacement error loss against the ground-truth futures; the same loss continues to supervise it during joint fine-tuning (Sec.~\ref{sec:training}).

\subsection{Forecast-to-Force Mechanism}
\label{sec:interface}

The anticipatory interaction law of Sec.~\ref{sec:law} turns these forecasts into a force by evaluating the first-contact time-to-collision along the forecasted futures.

\textbf{First-contact TTC on forecasted futures.}
For each pedestrian $i$, we form its undisturbed candidate motion by constant-velocity extrapolation, $\mathbf{x}_i(s) = \mathbf{x}_i^t + s\,\mathbf{v}_i^t$, and pair it with each forecasted neighbor trajectory $\hat{\mathbf{x}}_j(s)$ (Figure~\ref{fig:pipeline}(b)).
The history-conditioned forecast replaces the neighbor-side constant-velocity extrapolation of the original law, while pedestrian $i$ keeps the undisturbed extrapolation as its reference motion in the absence of further interaction.
With the regularized pairwise distance $d_{ij}(s) = \sqrt{\lVert \mathbf{x}_i(s) - \hat{\mathbf{x}}_j(s) \rVert^2 + \epsilon^2}$ and contact radius $R$, the first-contact TTC is
\begin{equation}
\tau_{ij} \;=\; \inf \{\, s \in (0, H] \;:\; d_{ij}(s) \le R \,\} ,
\label{eq:ttc}
\end{equation}
computed by scanning the discretized futures. We start at the first future sample ($\delta$) and linearly interpolate the sampled distances at the first crossing. This makes $\tau_{ij}$ piecewise differentiable almost everywhere through the selected segment; pairs that never come into contact take $\tau_{ij} = H$, and a smooth floor $\tilde{\tau}_{ij} = \sqrt{\tau_{ij}^2 + \tau_{\min}^2}$ with $\tau_{\min} = \delta$ keeps the energy finite as $\tau_{ij}$ approaches zero.

\textbf{TTC-based risk energy.}
Each interacting pair contributes the risk energy based on Eq.~\eqref{eq:law} evaluated at $\tilde{\tau}_{ij}$,
and pedestrian $i$ accumulates $C_i = \sum_{j} g_{ij}\, E(\tilde{\tau}_{ij})$ over its neighbors, where $g_{ij} = \sigma\!\big((R - d^{*}_{ij})/\ell\big)$ is a smooth gate on the closest predicted approach $d^{*}_{ij}$ that downweights pairs that never come close; the gate is treated as a constant during differentiation (Figure~\ref{fig:pipeline}(c)).

\textbf{Energy-derived anticipatory force.}
The anticipatory force is the weighted sum of negative pairwise energy gradients at the pedestrian's current position,
\begin{equation}
\mathbf{F}_{\mathrm{ant},i} \;=\; -\sum_j g_{ij}\,\nabla_{\mathbf{x}_i^t} E(\tilde{\tau}_{ij}),
\label{eq:force}
\end{equation}
following the force-field form of the anticipatory power law~\citep{karamouzas2014power} (Figure~\ref{fig:pipeline}(d)).
The focal velocity, gates and forecasted neighbor futures are held fixed during spatial differentiation. Because the model extrapolates each pedestrian's own motion and forecasts the other's, their anticipatory forces need not be equal and opposite.
The force magnitude is capped and gradients are clipped for numerical stability during training.

\subsection{Base Interaction Model}
\label{sec:parameterization}

The base model learns the interaction term $\mathbf{F}_{\mathrm{ped}}$ following the standard parameterization of prior physics-guided simulators~\citep{chen2024social,liu2026stddn}, and retains the analytic destination force of Sec.~\ref{sec:sfm}.
An equivariant graph encoder of equivariant graph convolutional layers (EGCLs)~\citep{satorras2021egnn} aggregates the relative states of the selected neighbors around each pedestrian, and a separate single-layer LSTM encodes the pedestrian's own recent motion history $\mathbf{h}_i^{t}$.
A direct acceleration head merges the two embeddings and outputs $\mathbf{F}_{\mathrm{ped}}$ in a single forward pass.
For scenes with static obstacles, an obstacle-encoding branch encodes the obstacle positions $E$ of Eq.~\eqref{eq:iteration} for the acceleration head.

\subsection{Training}
\label{sec:training}

ForCrowd first trains the base interaction model as a warm-up, and then integrates the forecast-to-force mechanism into it.

\textbf{Base warm-up.}
The base model (Sec.~\ref{sec:parameterization}) is first trained from scratch with multi-frame rollout training~\citep{chen2024social}: each training window rolls the simulator out autoregressively from its own predictions, and gradients flow through the full rollout.
The rollout loss supervises both the predicted accelerations and the integrated positions~\citep{liu2026stddn}, using a reverse discount factor that places greater weight on later rollout steps~\citep{zhang2022physics,chen2024social}:
\begin{equation}
\mathcal{L}_{\mathrm{roll}} \;=\; \sum_{t=1}^{T} w_t \big( \lVert \mathbf{a}^t - \bar{\mathbf{a}}^t \rVert^2 + \lVert \mathbf{x}^t - \bar{\mathbf{x}}^t \rVert^2 \big), \qquad w_t \propto \gamma^{\,T-t},
\label{eq:rollout_loss}
\end{equation}
where $\bar{\mathbf{a}}^t$ and $\bar{\mathbf{x}}^t$ are the ground-truth accelerations and positions, and the position error is accumulated through the differentiable rollout.

\textbf{Joint fine-tuning.}
The pretrained forecasting model is then attached through the forecast-to-force mechanism of Sec.~\ref{sec:interface}, and the full model is fine-tuned jointly, with the anticipatory force introduced gradually, under
\begin{equation}
\mathcal{L}_{\mathrm{joint}} \;=\; \mathcal{L}_{\mathrm{roll}} \;+\; \alpha\, \mathcal{L}_{\mathrm{fc}},
\label{eq:joint_loss}
\end{equation}
where $\mathcal{L}_{\mathrm{fc}}$ is the forecasting model's average displacement error against ground-truth futures.

\section{Experiments}
\label{sec:experiments}

We ask three questions: whether ForCrowd is simultaneously more accurate and closer to real-crowd collision levels than prior crowd simulation methods; whether that improvement can be attributed to the forecast-to-force mechanism; and which properties of the forecast-to-force mechanism carry the effect.

\subsection{Experimental Setup}
\label{sec:exp_setup}

\textbf{Datasets.}
We evaluate ForCrowd on four open-source trajectory datasets: UCY~\citep{lerner2007crowds}, GC (Grand Central station)~\citep{yi2015understanding}, ETH, and HOTEL~\citep{pellegrini2009you}.
These datasets span diverse scene types, spatial scales, durations, and pedestrian densities, providing a comprehensive benchmark for crowd simulation.
Following previous research~\citep{chen2024social,liu2026stddn}, we adopt the released dense-interaction segments and temporal splits.
Further dataset details are given in the supplementary material.

\textbf{Metrics.}
We adopt the evaluation metrics of previous research~\citep{chen2024social,liu2026stddn}: mean absolute error (MAE), optimal transport (OT) distance, maximum mean discrepancy (MMD), and collision count (Col.).
We further report the absolute relative collision deviation (RCD), which measures how far a model's collision count is from the reference obtained by replaying the real trajectories through the same evaluator. Because the deviation is absolute, colliding less often than the real crowd is penalized as much as colliding more often.
Definitions are given in the supplementary material.

\textbf{Baselines.}
We divide the baseline methods into physics-based and physics-guided methods.
Within the physics-based methods, we choose the widely used Cellular Automaton (CA)~\citep{sarmady2010simulating} and Social Force Model (SFM)~\citep{helbing1995social} for comparison.
For physics-guided methods, we select PCS~\citep{zhang2022physics}, whose backbone is graph networks, NSP~\citep{yue2022human}, based on sequence prediction models combined with CVAE, SPDiff~\citep{chen2024social}, which couples social-force decomposition with a conditional diffusion model, EnvSocial-Diff~\citep{zhao2026envsocial}, which conditions the same formulation on structured environmental context and individual--group interaction, and STDDN~\citep{liu2026stddn}, which regularizes microscopic rollouts with macroscopic continuity dynamics.
ForCrowd itself is trained on a single RTX 5090 with a native simulation step of 0.08\,s, and checkpoints are selected by validation MAE        .

\subsection{Overall Performance}
\label{sec:exp_main}

Tables~\ref{tab:main} and~\ref{tab:main_eth_hotel} report the comparison against all baselines.

\begin{table*}[t]
\centering
\small
\setlength{\tabcolsep}{2.0pt}
\begin{tabular}{lrrrrrr@{\hspace{5pt}}rrrrrr}
\toprule
& \multicolumn{6}{c}{UCY} & \multicolumn{6}{c}{GC} \\
\cmidrule(lr){2-7}\cmidrule(lr){8-13}
Method & MAE$\downarrow$ & OT$\downarrow$ & MMD$\downarrow$ & Col. & RCD$\downarrow$ & \shortstack{Params\\(M)}
       & MAE$\downarrow$ & OT$\downarrow$ & MMD$\downarrow$ & Col. & RCD$\downarrow$ & \shortstack{Params\\(M)} \\
\midrule
CA & 8.3360 & 79.4200 & 2.0220 & 4602 & 2544.8\% & N/A
   & 2.7080 & 5.4990 & 0.0620 & 1492 & 145.4\% & N/A \\
SFM & 2.5390 & 6.5710 & 0.1290 & 554 & 218.4\% & N/A
    & 1.2590 & 2.1140 & 0.0150 & 1368 & 125.0\% & N/A \\
PCS & 2.3134 & 6.2336 & 0.1070 & 474 & 172.4\% & 0.62
    & 1.0320 & 1.5963 & 0.0126 & \underline{764} & \underline{25.7\%} & 0.97 \\
NSP & 2.4006 & 6.3795 & 0.1199 & 438 & 151.7\% & 2.50
    & 0.9884 & 1.4893 & 0.0106 & 1006 & 65.5\% & 2.50 \\
SPDiff & 1.8760 & 4.0620 & 0.0710 & 738 & 324.1\% & 0.22
       & 1.0190 & 1.5630 & 0.0110 & 944 & 55.3\% & 0.20 \\
EnvSocial-Diff & 1.8550 & 3.8919 & \underline{0.0604} & 576 & 231.0\% & 58.20
               & 1.1308 & 1.9402 & 0.0170 & 1188 & 95.4\% & 58.20 \\
STDDN & \underline{1.7747} & \underline{3.6503} & 0.0631 & \underline{432} & \underline{148.3\%} & 0.07
      & \underline{0.8877} & \textbf{1.3582} & \textbf{0.0083} & 796 & 30.9\% & 0.17 \\
ForCrowd & \textbf{1.7687} & \textbf{3.4666} & \textbf{0.0594} & \textbf{214} & \textbf{23.0\%} & 0.26
                & \textbf{0.8861} & \underline{1.3877} & \underline{0.0084} & \textbf{732} & \textbf{20.4\%} & 0.21 \\
\bottomrule
\end{tabular}
\caption{Performance comparison on UCY and GC.
\textbf{Bold} and \underline{underline} show the best and second-best results, respectively.
The collision reference is obtained by scoring each dataset's ground-truth trajectories with the same collision rule applied to all models, giving 174 on UCY and 608 on GC.
The results of CA and SFM are directly copied from prior work~\citep{chen2024social,liu2026stddn}.}
\label{tab:main}
\end{table*}

\begin{table*}[t]
\centering
\small
\setlength{\tabcolsep}{2.0pt}
\begin{tabular}{lrrrrrr@{\hspace{5pt}}rrrrrr}
\toprule
& \multicolumn{6}{c}{HOTEL} & \multicolumn{6}{c}{ETH} \\
\cmidrule(lr){2-7}\cmidrule(lr){8-13}
Method & MAE$\downarrow$ & OT$\downarrow$ & MMD$\downarrow$ & Col. & RCD$\downarrow$ & \shortstack{Params\\(M)}
       & MAE$\downarrow$ & OT$\downarrow$ & MMD$\downarrow$ & Col. & RCD$\downarrow$ & \shortstack{Params\\(M)} \\
\midrule
CA & 0.5328 & 0.3102 & 0.3548 & 714 & 268.0\% & N/A
   & 0.7211 & 2.5318 & 0.4329 & 738 & 450.7\% & N/A \\
SFM & 0.4977 & 0.2371 & 0.2301 & 630 & 224.7\% & N/A
    & 0.6933 & 1.1903 & 0.3788 & 682 & 409.0\% & N/A \\
PCS & 0.4278 & 0.2068 & 0.1902 & 634 & 226.8\% & 0.88
    & 0.6573 & 1.0121 & 0.3577 & 692 & 416.4\% & 0.62 \\
NSP & 0.3972 & 0.1984 & 0.1766 & 591 & 204.6\% & 1.86
    & 0.6343 & 0.9372 & 0.3365 & 628 & 368.7\% & 1.57 \\
SPDiff & 0.3380 & 0.1646 & \underline{0.1090} & 608 & 213.4\% & 0.16
       & 0.5527 & 0.8706 & 0.2221 & 700 & 422.4\% & 0.18 \\
EnvSocial-Diff & 0.7757 & 0.2079 & 0.1398 & 623 & 221.1\% & 58.20
               & 0.6883 & 1.0183 & 0.2400 & 1012 & 655.2\% & 58.20 \\
STDDN & \underline{0.2952} & \underline{0.1445} & 0.1113 & \underline{544} & \underline{180.4\%} & 0.05
      & \underline{0.5186} & \underline{0.6918} & \underline{0.1672} & \underline{596} & \underline{344.8\%} & 0.20 \\
ForCrowd & \textbf{0.2666} & \textbf{0.1203} & \textbf{0.0883} & \textbf{68} & \textbf{64.9\%}$^{-}$ & 0.08
                & \textbf{0.5186} & \textbf{0.6728} & \textbf{0.1555} & \textbf{422} & \textbf{214.9\%} & 0.20 \\
\bottomrule
\end{tabular}
\caption{Performance comparison on HOTEL and ETH.
\textbf{Bold} and \underline{underline} show the best and second-best results, respectively.
Ties at the shown precision are ordered by unrounded values.
The collision reference is obtained by scoring each dataset's ground-truth trajectories with the same collision rule applied to all models, giving 194 on HOTEL and 134 on ETH.
$^{-}$ marks a collision count below the reference.}
\label{tab:main_eth_hotel}
\end{table*}

\begin{figure}[t]
\centering
\includegraphics[width=\columnwidth]{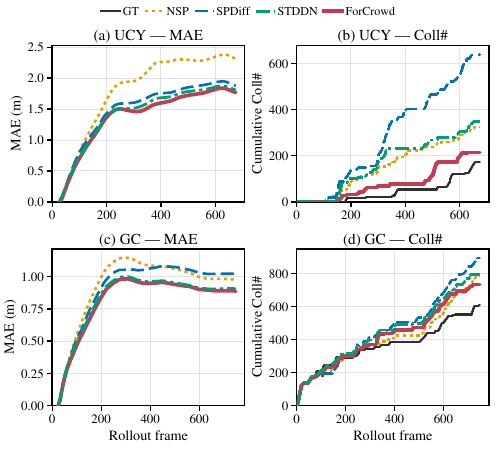}
\caption{MAE and cumulative collision counts over the UCY (top) and GC (bottom) rollouts.}
\label{fig:timeframe_mae_collision}
\end{figure}

\begin{figure}[t]
\centering
\includegraphics[width=\columnwidth]{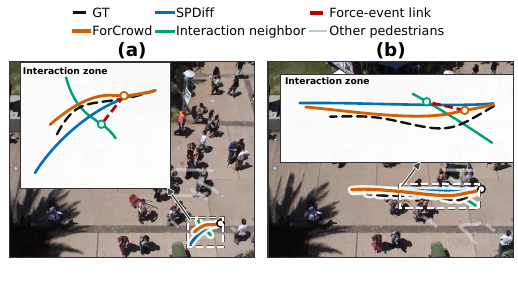}
\caption{Comparison with baselines on UCY. The red link marks the step at which the anticipatory force first acts on the pair.}
\label{fig:qualitative}
\end{figure}

ForCrowd attains the lowest MAE and the smallest RCD on all four datasets, improving MAE by up to 9.68\% and reducing RCD by 20.6--84.5\% relative to the second-best method.
Figure~\ref{fig:timeframe_mae_collision} complements the aggregate results by tracing MAE and cumulative collision counts throughout the UCY and GC rollouts.
Figure~\ref{fig:qualitative}                      shows two examples of pedestrian encounters in the UCY dataset. In both examples, ForCrowd follows the observed pedestrian trajectory more closely than SPDiff.
This answers our first question: among the comparison approaches, ForCrowd attains the best simulation position accuracy while matching real-crowd collision levels most closely.

In addition, ForCrowd uses 0.26M trainable parameters on UCY and 0.21M on GC, placing it in the same parameter range as SPDiff and STDDN.
This parameter efficiency stems from the energy-gradient design of the anticipatory force, which avoids an additional learned force module and leaves a single-layer LSTM as the only learned component added by the mechanism.

\subsection{Ablation Study}
\label{sec:exp_ablation}

\begin{table}[t]
\centering
\small
\setlength{\tabcolsep}{3.2pt}
\begin{tabular}{llcc}
\toprule
Type & Variant & MAE$\downarrow$ & RCD$\downarrow$ \\
\midrule
\multicolumn{2}{l}{\textbf{ForCrowd}} & \textbf{1.7687} & \textbf{23.0\%} \\
\midrule
\multirow{3}{*}{\shortstack[l]{Force\\activation}}
 & Base (force off throughout) & 1.776 & 241\% \\
 & Joint, force off at inference & 1.7713 & 226.4\% \\
 & Base, force on at inference & 1.7800 & \underline{46.0\%} \\
\midrule
\multirow{4}{*}{\shortstack[l]{Base interaction\\model}}
 & SPDiff & 1.8760 & 324.1\% \\
 & SPDiff + anticipatory force & 1.8347 & 89.7\% \\
 & STDDN & 1.7747 & 148.3\% \\
 & STDDN + anticipatory force & \underline{1.7687} & 54.0\% \\
\bottomrule
\end{tabular}
\caption{Ablation study on UCY. Ties at the shown precision are ordered by unrounded values.}
\label{tab:ablation}
\end{table}

Table~\ref{tab:ablation} reports force-activation ablations and comparisons between two base interaction models on UCY, supporting two findings.
First, disabling the anticipatory force at inference after joint training leaves MAE almost unchanged but raises RCD by an order of magnitude, showing that the forecast-to-force mechanism is necessary for collision fidelity.
The mechanism remains effective without joint fine-tuning; joint training recovers the small loss in accuracy and halves the remaining RCD.

Second, adding the mechanism improves MAE and RCD by 2.2\% and 72.3\% for SPDiff and by 0.34\% and 63.6\% for STDDN, showing that the effect extends to both base interaction models.

This answers our second question: the ablations show that the improvement comes from the forecast-to-force mechanism.

\subsection{Analysis of Forecast-to-Force Design Choices}
\label{sec:exp_conversion}

We further ablate the forecast source, encounter summary, and risk-energy form   .
Encounter-summary and risk-energy variants are rescaled to match the root-mean-square magnitude of the ForCrowd reference force before clipping and are then fine-tuned from the same parent weights.
Table~\ref{tab:conversion} shows that ForCrowd performs best on both metrics across the tested variant groups.

\begin{table}[t]
\centering
\small
\setlength{\tabcolsep}{3.5pt}
\begin{tabular}{llcc}
\toprule
Type & Variant & MAE$\downarrow$ & RCD$\downarrow$ \\
\midrule
\multicolumn{2}{l}{\textbf{ForCrowd}: $\tau^{-2}e^{-\tau/\tau_0}$} & \textbf{1.7687} & \textbf{23.0\%} \\
\midrule
\multirow{3}{*}{\shortstack[l]{Forecast\\source}}
 & Constant-velocity forecasts & 1.7942 & \underline{26.4\%} \\
 & Ground-truth forecasts & 1.7709 & 202.3\% \\
 & Neighbor-conditioned & 1.801 & 56\% \\
\midrule
\multirow{2}{*}{\shortstack[l]{Encounter\\summary}}
 & Closest approach & 1.7985 & 43.7\% \\
 & Path integral & 1.8953 & 51.7\%$^{-}$ \\
\midrule
\multirow{2}{*}{\shortstack[l]{Energy\\term}}
 & $\tau^{-2}$ (no cutoff) & \underline{1.7697} & 27.6\% \\
 & $e^{-\tau/\tau_0}$ (no power) & 1.8285 & 124.1\% \\
\midrule
Cutoff shape & $\tau^{-2}$$e^{-(\tau/\tau_0)^2}$ (Gaussian) & 1.7851 & \underline{26.4\%} \\
\midrule

\bottomrule
\end{tabular}
\caption{Ablation of the forecast source, encounter summary, and risk-energy form    on UCY.
$^{-}$ marks a collision count below the real-trajectory reference.
}
\label{tab:conversion}
\end{table}

First, replacing history-conditioned forecasts with the neighbor-side constant-velocity extrapolation inherited from the original interaction law degrades both metrics.
        Replacing the predicted neighbor trajectories with ground-truth trajectories increases RCD from 23.0\% to 202.3\%.
Because annotated futures already contain the neighbor's avoidance, the force may count that response twice; history-conditioned forecasts may therefore provide a more useful continuation signal.

Second, replacing first-contact time-to-collision with either closest approach or a time-discounted path integral increases both MAE and RCD, indicating that first-contact TTC provides the most effective encounter summary among the tested variants.

Third,                              we examine the contribution of each term in the interaction energy law.
                  The power-law term sharply increases the interaction energy as predicted contact becomes imminent, while the exponential cutoff downweights encounters predicted to occur farther in the future. On UCY, removing the power-law term raises MAE to 1.8285 and RCD to 124.1\%, whereas removing the cutoff raises them only to 1.7697 and 27.6\%, respectively.

Fourth, the 3.2-second horizon limits the temporal range over which the cutoff can act: removing it has little effect, and replacing it with a Gaussian cutoff of the same timescale improves neither metric.

This answers our third question: the mechanism benefits from history-conditioned forecasts, first-contact TTC, and near-contact power-law amplification, while the cutoff has limited influence.

\section{Conclusion}
\label{sec:conclusion}

ForCrowd is a crowd simulation framework with an explicit forecast-to-force mechanism.
This mechanism maps first-contact time-to-collision to risk energy and differentiates that energy with respect to position to obtain an anticipatory force.
Across four real-world crowd datasets, ForCrowd attains the best simulation position accuracy and the closest match to real-crowd collision levels.
Ablations show that these improvements come from the forecast-to-force mechanism.
The mechanism benefits from history-conditioned forecasts, first-contact TTC, and near-contact power-law amplification      .
Taken together, these findings show that explicitly modeling anticipation through trajectory forecasts as internal interaction signals improves both simulation accuracy and collision fidelity in long-term crowd simulation.

\section*{Acknowledgments}
This work was supported by the National Research Foundation of Korea (NRF) grant funded by the Korea government (MSIT) (RS-2025-02223612).

\bibliography{references}

\clearpage
\appendix
\setcounter{table}{0}
\renewcommand{\thetable}{S\arabic{table}}
\setcounter{equation}{0}
\renewcommand{\theequation}{S\arabic{equation}}
\setcounter{dbltopnumber}{2}
\renewcommand{\dbltopfraction}{0.95}
\renewcommand{\dblfloatpagefraction}{0.8}
\renewcommand{\textfraction}{0.05}
\twocolumn[{\centering\Large\bfseries Supplementary Material\par\vspace{1em}}]
\begin{table*}[t!]
\centering
\small
\setlength{\tabcolsep}{4pt}
\begin{tabular}{lrrrrrrrr}
\toprule
& \multicolumn{2}{c}{UCY} & \multicolumn{2}{c}{GC} & \multicolumn{2}{c}{HOTEL} & \multicolumn{2}{c}{ETH} \\
\cmidrule(lr){2-3}\cmidrule(lr){4-5}\cmidrule(lr){6-7}\cmidrule(lr){8-9}
Method & DTW$\downarrow$ & FDE$\downarrow$ & DTW$\downarrow$ & FDE$\downarrow$ & DTW$\downarrow$ & FDE$\downarrow$ & DTW$\downarrow$ & FDE$\downarrow$ \\
\midrule
CA               & -- & 13.9788 & -- & 4.9376 & -- & 0.9641 & -- & 1.2343 \\
SFM              & -- & 3.4871 & -- & 2.1031 & -- & 0.8731 & -- & 1.1489 \\
PCS              & 0.9887 & 3.0814 & 0.4378 & 1.9742 & 0.2201 & 0.7641 & 0.3101 & 0.9514 \\
NSP              & 0.9965 & 3.4781 & \textbf{0.3329} & 1.4124 & 0.1883 & 0.6971 & 0.2843 & 0.9312 \\
SPDiff           & 0.7541 & 3.0714 & 0.3530 & 1.3842 & \underline{0.1444} & 0.5931 & 0.2275 & 0.8536 \\
EnvSocial-Diff   & 0.7264 & \underline{1.9483} & 0.3563 & \underline{1.1484} & 0.2303 & 0.7379 & 0.3409 & 0.8473 \\
STDDN            & \textbf{0.6918} & 2.9413 & \underline{0.3454} & 1.3628 & 0.1464 & \underline{0.5841} & \underline{0.2221} & \underline{0.8391} \\
ForCrowd  & \underline{0.7219} & \textbf{1.8861} & 0.3513 & \textbf{0.8969} & \textbf{0.1240} & \textbf{0.3110} & \textbf{0.2214} & \textbf{0.7020} \\
\bottomrule
\end{tabular}
\caption{Dynamic time warping distance and final displacement error on the four datasets. \textbf{Bold} and \underline{underline} show the best and second-best results, respectively.}
\label{tab:supp_dtw_fde}
\end{table*}

\begin{table*}[t!]
\centering
\small
\begin{tabular}{lrrrr}
\toprule
 & UCY & GC & ETH & HOTEL \\
\midrule
Energy exponent $p$ & 2 & 1.5 & 2 & 2 \\
Cutoff timescale $\tau_0$ (s) & 8 & 5 & 5 & 5 \\
Contact radius (m) & 0.6 & 0.4 & 0.4 & 0.4 \\
Destination relaxation $\tau_{\mathrm{dest}}$ & 1.083 & 2.2 & 1.8 & 1.0 \\
Training gain $\lambda$ & 0.70 & 0.20 & 0.10 & 0.10 \\
Inference gain $\lambda$ & 0.70 & 0.15 & 0.01 & 0.10 \\
Conversion scale & 1.0 & 1.531 & 1.0 & 1.0 \\
Forecast loss weight $\alpha$ & 2.0 & 1.0 & 1.0 & 1.0 \\
Base-simulator learning rate & $5{\times}10^{-6}$ & $5{\times}10^{-8}$ & $1{\times}10^{-7}$ & $1{\times}10^{-7}$ \\
Forecaster learning rate & $5{\times}10^{-4}$ & $5{\times}10^{-7}$ & $1{\times}10^{-6}$ & $1{\times}10^{-6}$ \\
\bottomrule
\end{tabular}
\caption{Final per-dataset values of the recalibrated quantities. All remaining hyperparameters are shared across the four datasets and given in the text.}
\label{tab:supp_params}
\end{table*}

\section{Dataset Details}
\label{app:data}

All four datasets are real-world pedestrian trajectories reconstructed from surveillance recordings.
Trajectories are expressed in world coordinates and resampled to a common simulation time step of $0.08$\,s.

\paragraph{GC.}
GC records the concourse of a large railway station, from which we take the $20 \times 20$\,m region and the dense-interaction segment released by SPDiff; the original recording is sampled at $0.8$\,s, and inserting nine intermediate frames between consecutive observations yields the common $0.08$\,s time step.

\paragraph{UCY.}
UCY is the students sequence, a 216-second outdoor recording of a university campus walkway.

\paragraph{ETH and HOTEL.}
ETH and HOTEL are two outdoor scenes recorded from an elevated viewpoint, and they contain sparser crowds and a wider spread of walking speeds than GC and UCY.

\paragraph{Temporal splits.}
We adopt the released temporal splits of SPDiff~\citep{chen2024social} on GC and UCY, and the training and test splits of STDDN~\citep{liu2026stddn} on ETH and HOTEL.

\section{Metric Definitions}
\label{app:metrics}

This section defines the metrics named in the main paper; the base metrics follow previous research~\citep{chen2024social,liu2026stddn}, and RCD is derived from the same collision counts.

\paragraph{MAE.}
Mean absolute error (MAE) is the mean Euclidean distance between simulated and real positions, taken over every valid pedestrian-frame of a rollout,
\begin{equation}
\mathrm{MAE} = \frac{1}{N}\sum_{i=1}^{N} \lVert \mathbf{p}_i - \hat{\mathbf{p}}_i \rVert_2 ,
\end{equation}
where $\mathbf{p}_i$ and $\hat{\mathbf{p}}_i$ are the real and simulated positions and $N$ is the number of valid pedestrian-frames, so the reported values are in meters.

\paragraph{OT.}
Optimal transport (OT) distance quantifies the transportation cost between the simulated and real trajectory distributions $P$ and $Q$,
\begin{equation}
\mathrm{OT}(P \Vert Q) = \inf_{\pi} \int \pi(x, y)\, c(x, y)\, \mathrm{d}x\, \mathrm{d}y ,
\end{equation}
subject to the marginal constraints $\int \pi(x, y)\, \mathrm{d}y = P(x)$ and $\int \pi(x, y)\, \mathrm{d}x = Q(y)$, where $\pi(x, y)$ is the transportation plan, approximated with the Sinkhorn algorithm, and $c(x, y) = \lVert x - y \rVert_2^2$.

\paragraph{MMD.}
Maximum mean discrepancy (MMD) compares the two distributions through their mean embeddings in a reproducing kernel Hilbert space,
\begin{equation}
\mathrm{MMD}^2(P \Vert Q) = \bigl\lVert \mathbb{E}_{x \sim P}[\phi(x)] - \mathbb{E}_{y \sim Q}[\phi(y)] \bigr\rVert^2 ,
\end{equation}
where $\phi(\cdot)$ is the feature map induced by a Gaussian kernel.

\paragraph{DTW.}
Dynamic time warping (DTW) measures the shape similarity of two trajectory sequences $X = (x_1, \dots, x_n)$ and $Y = (y_1, \dots, y_m)$ under non-linear temporal alignment,
\begin{equation}
\mathrm{DTW}(X, Y) = \min_{w \in \mathcal{W}} \sum_{(i, j) \in w} \lVert x_i - y_j \rVert_2 ,
\end{equation}
where $\mathcal{W}$ is the set of admissible alignment paths.

\paragraph{FDE.}
Final displacement error (FDE) is the same quantity as MAE evaluated only at the last simulated frame of each pedestrian.

\paragraph{Collision count.}
Two pedestrians closer than $0.5$\,m in a frame count as a collision, and collisions are summed over all frames.
Pairs that stay within the threshold for more than 25 frames in the real data are filtered out as walking companions.
The real trajectories are replayed through this same evaluator to obtain the reference collision count of each dataset.

\paragraph{RCD.}
Relative collision deviation (RCD) is then the absolute relative gap between the collision count $C$ of a model and the reference count $C_{\mathrm{real}}$,
\begin{equation}
\mathrm{RCD} = \frac{\lvert C - C_{\mathrm{real}} \rvert}{C_{\mathrm{real}}} .
\end{equation}

\paragraph{Parameter count.}
\textit{Params} denotes the number of learned parameters in a model, and analytic baselines without learned parameters are reported as not applicable.

\paragraph{DTW and FDE results.}
The comparison tables in the main paper omit DTW and FDE for space; Table~\ref{tab:supp_dtw_fde} reports them for all methods on the four datasets.
A dash marks a value not evaluated by the corresponding source.

\begin{table*}[t!]
\centering
\small
\begin{tabular}{lcccc}
\toprule
Method & MAE$\downarrow$ & OT$\downarrow$ & MMD$\downarrow$ & Col.$\downarrow$ \\
\midrule
\multicolumn{5}{l}{\textit{UCY}} \\
SPDiff         & 1.881 $\pm$ 0.015   & 4.071 $\pm$ 0.062 & 0.0713 $\pm$ 0.0018 & 731 $\pm$ 30 \\
EnvSocial-Diff & 1.858 $\pm$ 0.014   & 3.902 $\pm$ 0.058 & \underline{0.0607 $\pm$ 0.0016} & 581 $\pm$ 26 \\
STDDN          & \underline{1.7758 $\pm$ 0.0026} & \underline{3.655 $\pm$ 0.013} & 0.0632 $\pm$ 0.0004 & \underline{434 $\pm$ 4} \\
ForCrowd       & \textbf{1.7692 $\pm$ 0.0024} & \textbf{3.470 $\pm$ 0.012} & \textbf{0.0595 $\pm$ 0.0004} & \textbf{215 $\pm$ 3} \\
\midrule
\multicolumn{5}{l}{\textit{GC}} \\
SPDiff         & 1.022 $\pm$ 0.008   & 1.567 $\pm$ 0.024 & 0.0111 $\pm$ 0.0003 & 936 $\pm$ 40 \\
EnvSocial-Diff & 1.134 $\pm$ 0.009   & 1.946 $\pm$ 0.030 & 0.0171 $\pm$ 0.0004 & 1196 $\pm$ 50 \\
STDDN          & \underline{0.8881 $\pm$ 0.0014} & \textbf{1.359 $\pm$ 0.005} & \textbf{0.0083 $\pm$ 0.0001} & \underline{799 $\pm$ 6} \\
ForCrowd       & \textbf{0.8865 $\pm$ 0.0013} & \underline{1.389 $\pm$ 0.005} & \underline{0.0084 $\pm$ 0.0001} & \textbf{734 $\pm$ 6} \\
\midrule
\multicolumn{5}{l}{\textit{HOTEL}} \\
SPDiff         & 0.3387 $\pm$ 0.0030 & 0.1650 $\pm$ 0.0026 & \underline{0.1094 $\pm$ 0.0028} & 603 $\pm$ 27 \\
EnvSocial-Diff & 0.777 $\pm$ 0.007   & 0.2084 $\pm$ 0.0032 & 0.1403 $\pm$ 0.0035 & 628 $\pm$ 28 \\
STDDN          & \underline{0.2955 $\pm$ 0.0010} & \underline{0.1447 $\pm$ 0.0010} & 0.1115 $\pm$ 0.0014 & \underline{546 $\pm$ 9} \\
ForCrowd       & \textbf{0.2668 $\pm$ 0.0009} & \textbf{0.1204 $\pm$ 0.0009} & \textbf{0.0884 $\pm$ 0.0011} & \textbf{69 $\pm$ 5} \\
\midrule
\multicolumn{5}{l}{\textit{ETH}} \\
SPDiff         & 0.5532 $\pm$ 0.0046 & 0.872 $\pm$ 0.013   & 0.2228 $\pm$ 0.0056 & 694 $\pm$ 31 \\
EnvSocial-Diff & 0.689 $\pm$ 0.006   & 1.020 $\pm$ 0.015   & 0.2406 $\pm$ 0.0060 & 1018 $\pm$ 45 \\
STDDN          & \underline{0.5188 $\pm$ 0.0008} & \underline{0.6923 $\pm$ 0.0024} & \underline{0.1674 $\pm$ 0.0010} & \underline{598 $\pm$ 5} \\
ForCrowd       & \textbf{0.5185 $\pm$ 0.0008} & \textbf{0.6733 $\pm$ 0.0024} & \textbf{0.1557 $\pm$ 0.0010} & \textbf{423 $\pm$ 4} \\
\bottomrule
\end{tabular}
\caption{Mean $\pm$ standard deviation over ten independent runs on the four datasets. \textbf{Bold} and \underline{underline} show the best and second-best results, respectively.}
\label{tab:supp_meanstd}
\end{table*}

\section{Implementation Details}
\label{app:impl}

The training recipe and model configuration are described below; the per-dataset hyperparameters are listed in Table~\ref{tab:supp_params}.

\paragraph{Training.}
We train ForCrowd using Adam with a constant learning-rate schedule, a batch size of 32, and gradient-norm clipping at $1.0$.
Before coupling, the forecasting model and base simulator are pretrained as described in the main paper.
During joint fine-tuning, $\lambda$ is zero for two epochs, rises linearly to its training target over the next four epochs, and then stays fixed. The forecaster is trained with loss weight $\alpha$. For the final ETH rollout, we combined the pretrained base and forecaster at $\lambda=0.01$ without joint fine-tuning.
All stages share the same rollout form: each rollout observes 8 frames and simulates 20 at a native step of $0.08$\,s, with a rollout discount of $0.9$ on UCY and uniform time weights for the position and acceleration losses on the other datasets.

\paragraph{Anticipatory mechanism.}
The forecasting model is a single-layer long short-term memory (LSTM) model of hidden size 64 that observes 8 frames and predicts 8 steps at a stride of 5 frames, so one forecast interval is $0.4$\,s and the forecast horizon is $3.2$\,s.
It attains 0.40\,m on UCY and 0.31\,m on GC in average displacement error (ADE) over a 3.2-second horizon.
First-contact time-to-collision is computed against the focal pedestrian's constant-velocity reference motion and smoothed as $\sqrt{\tau^2+(0.4\,\mathrm{s})^2}$.
The energy uses a gain of $k = 0.5$, and the risk gate uses width $0.15$\,m, smoothing $0.05$\,m, and temperature $1.0$. The selected configurations retain the inverse-square term of Eq. (3) in the main paper for UCY, ETH, and HOTEL and use $\tau^{-1.5}$ for GC, with the energy multiplied by the conversion scale in Table~\ref{tab:supp_params}.
Each pedestrian accumulates the force over at most six neighbors within 4\,m and a $90^{\circ}$ field of view, and the result is clipped in $L_2$ norm at $2.0\,\mathrm{m/s^2}$ before being injected with the gain $\lambda$.

\paragraph{Ablation variants.}
The forecast-source and encounter-summary variants are as follows.

\paragraph{Ground-truth forecasts.}
This variant replaces the learned forecasts with ground-truth future annotations, completed by constant-velocity extrapolation where annotations are unavailable.

\paragraph{Constant-velocity forecasts.}
This variant replaces the forecasts entirely with a constant-velocity extrapolation of each pedestrian's current motion.

\paragraph{Closest approach.}
This variant summarizes each predicted encounter by its minimum separation $d_{\min}$ over the horizon, computed as a soft minimum of the predicted inter-pedestrian distance, and converts it to a risk $\exp\bigl((R - d_{\min})/\ell\bigr)$, so the encounter is described by how close the two pedestrians get without encoding when the contact happens.

\paragraph{Path integral.}
This variant evaluates a proximity risk $\mathrm{softplus}\bigl((R - d)/\ell\bigr)$ at every predicted step and averages it with weights $e^{-t/\tau_0}$, spreading the risk over the horizon instead of a single first-contact summary.

\paragraph{Checkpoint selection.}
Checkpoints are selected by validation MAE under a fixed epoch budget, evaluated every two epochs, with early stopping after three consecutive evaluations worse than the best.

\paragraph{Computing infrastructure.}
The original benchmark models were trained and evaluated on a single machine with one NVIDIA GeForce RTX 5090 GPU with 32\,GB of memory, an Intel Xeon E5-2682 v4 CPU, and 128\,GB of system memory, running Ubuntu 20.04, using Python 3.10, PyTorch 2.7.1 built for CUDA 12.8, and NumPy 2.2.6.

\paragraph{Number of runs and seeds.}
For the four methods in Table~\ref{tab:supp_meanstd}, each result on every dataset is obtained from ten independent training runs with different random seeds, each fixed in the training configuration of that run, and the table reports the mean and standard deviation of MAE, OT, MMD, and the collision count.
The tables in the main paper and Table~\ref{tab:supp_dtw_fde} report the evaluation of a single selected checkpoint per method; for ForCrowd, these checkpoints use seed 123 on UCY and seed 777 on the other datasets. Two-sided Welch tests on ten runs (nominal 0.05 level, unadjusted) favored ForCrowd over STDDN for MAE on UCY, GC and HOTEL; the ETH difference was not significant ($p=0.41$). RCD favored ForCrowd on all four datasets at 0.5\,m. STDDN had lower mean OT and MMD on GC.

\paragraph{Hyperparameter search.}
Hyperparameters are selected by validation MAE under the checkpoint-selection protocol described above.
During development we explored the gain $\lambda$ through per-dataset sweeps over grids within $[0.01, 1.20]$; the energy exponent $p$ over $\{1.5, 1.75, 2, 2.25, 2.5\}$ with finer refinements near $2$; the cutoff timescale $\tau_0$ over $\{5, 6, 7, 8, 9, 10, 12\}$\,s with quarter-step refinements around the selected value; the two learning rates over order-of-magnitude ladders between $5{\times}10^{-8}$ and $5{\times}10^{-4}$; and the form and relative weighting of the direction and magnitude losses.
We also swept the energy scale $k$ and forecast loss weight $\alpha$. The final settings are those reported in Table~\ref{tab:supp_params}.

\paragraph{Additional comparisons.}
On UCY, destination attraction plus constant-velocity TTC~\citep{karamouzas2014power}, without a learned interaction term, gave MAE 2.316\,m and RCD 57\% (ForCrowd: 1.769\,m and 23\%). The baseline gain of 0.7 was selected on three training segments ($k=1.5$, $\tau_0=3$\,s).
In clean UCY rollouts, forecast ADE and FDE increased by at most 0.11 and 0.33\,m relative to the first quarter. With Gaussian forecast noise increasing linearly to endpoint standard deviations of 0.1, 0.2 and 0.4\,m, UCY MAE was $1.769\pm0.004$, $1.770\pm0.006$ and $1.796\pm0.006$\,m; RCD (\%) was $48\pm35$, $30\pm6$ and $64\pm12$, respectively (three seeds).
At collision thresholds of 0.4, 0.5 and 0.6\,m, UCY RCD was 11/23/40\% for ForCrowd and 93/148/163\% for STDDN, using the observed count at each threshold.
On GC, F1 over pedestrian IDs involved in collisions was $59.56\%$ for ForCrowd and 48.19\% for STDDN. Position MSE over observed colliding pair-frames was 1.082 and 1.246\,m$^2$, respectively.
On Narrow-door (\url{https://doi.org/10.34735/ped.2013.9}), MAE averaged equally over four runs was 2.401\,m for ForCrowd and 2.872\,m for STDDN.

\section{Usage of LLMs}
\label{app:llms}

All aspects of this work, including the conceptualization, methodology, experiments, and analysis, were independently carried out by the authors.
The final manuscript was refined with the assistance of a large language model for language polishing to improve clarity and coherence.
However, the intellectual content and scientific contributions remain solely the work of the authors.

\end{document}